\documentclass[10pt,twocolumn,letterpaper]{article}

\usepackage[pagenumbers]{cvpr}

\usepackage[T1]{fontenc}
\usepackage{stfloats}

\usepackage{colortbl}
\newsavebox{\resulttablebox}
\NewDocumentEnvironment{fullwidthtabular}{m m +b}{%
  \begin{lrbox}{\resulttablebox}%
    \begin{tabular}{@{}#2@{}}#3\end{tabular}%
  \end{lrbox}%
  \ifdim\wd\resulttablebox>#1\relax
    \resizebox{#1}{!}{\usebox{\resulttablebox}}%
  \else
    \begin{tabular*}{#1}{@{\extracolsep{\fill}}#2@{}}#3\end{tabular*}%
  \fi
}{}

\newcommand{\ourmodel}{PinMix}

\definecolor{linkblue}{rgb}{0.21,0.49,0.74}
\usepackage[pagebackref,breaklinks,colorlinks,allcolors=linkblue]{hyperref}

\title{PinMix: Image-Guided Coordinate-based Fusion of Geospatial Foundation Representations}

\author{%
Yuru Jia\textsuperscript{1,2} \quad
Valerio Marsocci\textsuperscript{3} \quad
Maarten Vergauwen\textsuperscript{2} \quad
Andrea Nascetti\textsuperscript{1}
\vspace{5bp}
\\
{\small \textsuperscript{1}KTH Royal Institute of Technology} \quad
{\small \textsuperscript{2}KU Leuven} \quad
{\small \textsuperscript{3}European Space Agency, $\Phi$-lab} \\
\vspace{-20bp}
}

\begin{document}
\maketitle
\suppressfloats[t]
\setlength{\textfloatsep}{12pt plus 2pt minus 2pt}

\begin{abstract}
Pretrained geospatial representations are increasingly accessible, whether extracted from foundation models or distributed as precomputed Earth embeddings. 
Developed from diverse observations and learning objectives, these representations offer different views of the same landscape.
Combining them offers an opportunity to bring together information that no single representation captures equally well, but how to best harness their distinct strengths for downstream tasks remains an open question.
We introduce \ourmodel{}, a lightweight coordinate-based framework that approaches the fusion of complementary representations as an image-guided readout at each queried location.
Guided by fine-grained spatial cues and pretrained feature context, \ourmodel{} jointly attends to nearby tokens across heterogeneous representations, learning both where to read and which sources to draw from at queried locations.
Across seven dense-prediction benchmarks, \ourmodel{} consistently improves over individual representations and outperforms established fusion methods.
In particular, it improves crop-mapping mIoU on PASTIS-HD by 17.3\% and reduces canopy-height MAE on Open-Canopy-Small by 15.2\% relative to feature concatenation, with approximately 0.26\,M trainable parameters.
Beyond these benchmarks, we extend this fusion to change detection without requiring paired pre- and post-event high-resolution imagery, and demonstrate strong generalization to unseen events.
Together, these findings indicate that the proposed lightweight fusion can make effective use of the growing ecosystem of pretrained geospatial representations, unlocking their combined value across diverse tasks and observation settings. Code is available at \url{https://github.com/yurujaja/pinmix}.
\end{abstract}

\begin{figure}[t]
    \centering
    \begin{subfigure}{\columnwidth}
        \centering
        \includegraphics[width=\linewidth]{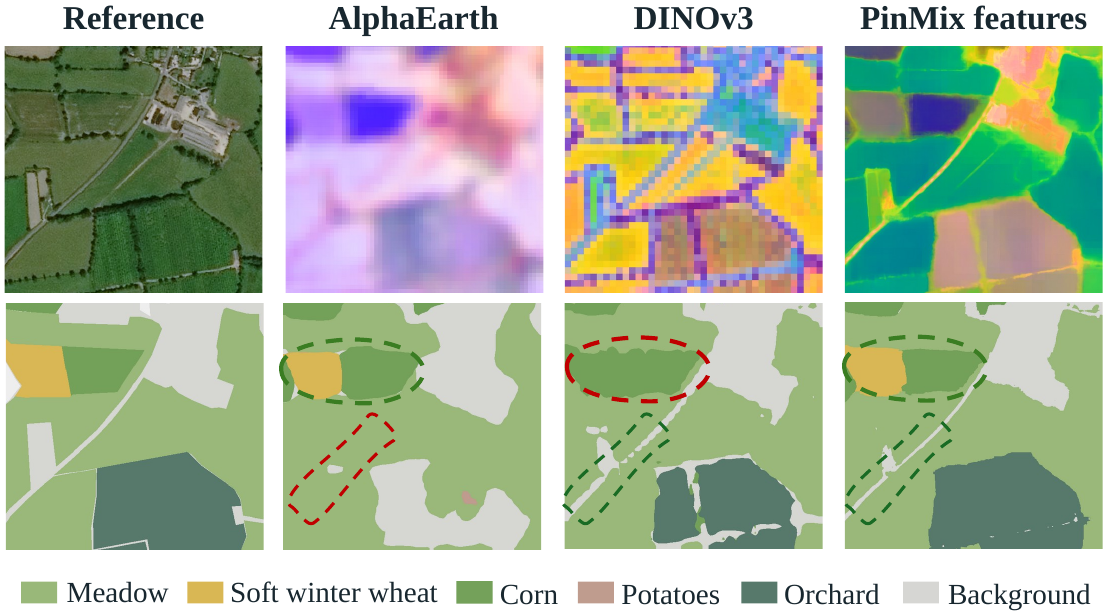}
        \caption{}
        \label{fig:motivation_a}
    \end{subfigure}

    \vspace{0.4em}

    \begin{subfigure}{\columnwidth}
        \centering
        \includegraphics[width=\linewidth]{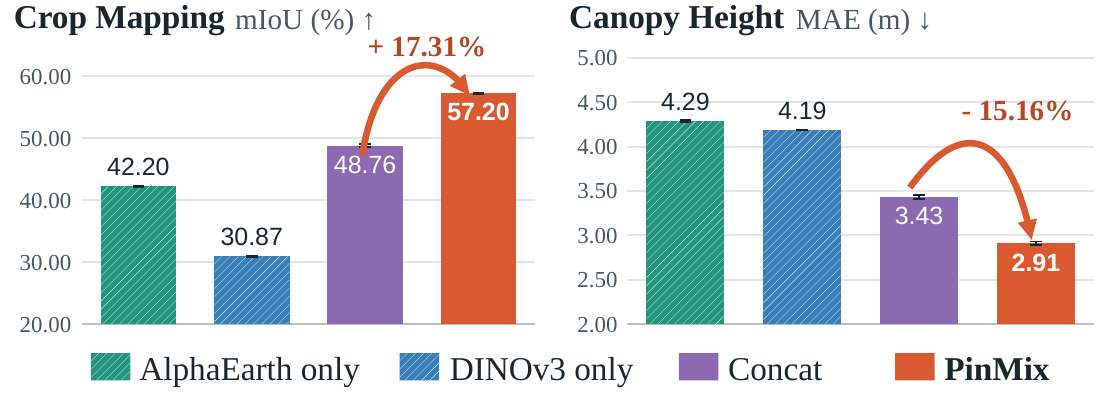}
        \caption{}
        \label{fig:motivation_b}
    \end{subfigure}

    \caption{\textbf{No single geospatial representation has it all: PinMix combines distinct strengths for fine-scale mapping.}
    \textbf{\subref{fig:motivation_a}} In PASTIS-HD~\cite{astruc2024omnisat} crop mapping, AlphaEarth~\cite{brown2025alphaearth} identifies a wheat parcel, while DINOv3~\cite{simeoni2025dinov3} delineates a narrow corridor; PinMix captures both. Green and red dashed outlines highlight agreement and disagreement with ground truth, respectively.
    \textbf{\subref{fig:motivation_b}} Performance on PASTIS-HD crop mapping and Open-Canopy-Small~\cite{fogel2025opencanopy} canopy-height estimation. The stronger single source depends on the task. \ourmodel{} substantially outperforms both individual representations and their concatenation on both tasks.}
    \label{fig:motivation}
\end{figure}

\section{Introduction}
\label{sec:intro}

Earth observation (EO) offers diverse views of the same landscape across sensors, spatial resolutions, and acquisition times.
Geospatial foundation models (GeoFMs) turn these observations into reusable representations, drawing on different data sources, architectures, and learning objectives~\cite{zhu2024foundations,astruc2025anysat,jakubik2025terramind,klemmer2025satclip,jia2025can,zhang2025skysensev2,bastani2023satlaspretrain,wang2025copernicus}.
Precomputed Earth embedding products further make this knowledge available as location-indexed features~\cite{earthembeddings,stewart2026earthembeddings,gilch2026howtoembed}, allowing downstream models to access geospatial context without processing the underlying raw satellite archives.
Yet no single representation is best suited to every downstream task~\cite{pangaea,corley2026noone}, since the information each retains is shaped by its input sensors and design choices.
Consequently, useful spatial, spectral, and temporal evidence remains distributed across independently pretrained models and products.

This limitation is particularly relevant when mapping requires both fine spatial structure and temporal or spectral context.
Satellite-pretrained DINOv3~\cite{simeoni2025dinov3,dinov3_vitl16_sat493m_hf} learns visual priors from mono-temporal sub-meter RGB imagery, capturing local appearance, object shapes, and spatial relationships, but lacks direct observations of seasonal dynamics or spectral responses beyond visible bands.
In contrast, Earth embedding products such as AlphaEarth Foundations~\cite{brown2025alphaearth}, TESSERA v1/v2~\cite{feng2025tessera,feng2026tesserav2}, and OlmoEarth v1.3~\cite{tseng2026olmoearth} summarize multisensor time series on 10\,m grids, providing rich temporal and spectral context at a coarser spatial resolution.
Their distinct strengths are illustrated in \cref{fig:motivation_a}: AlphaEarth identifies a wheat parcel that DINOv3 misses, while DINOv3 better delineates a narrow corridor.
The distinction is also reflected across tasks in \cref{fig:motivation_b}: AlphaEarth performs better on crop mapping, where seasonal patterns aid crop discrimination~\cite{astruc2024omnisat}, whereas DINOv3 achieves lower canopy-height error, where fine spatial structure provides useful cues~\cite{fogel2025opencanopy}.
Combining the representations improves performance over either single-source baseline on both tasks, suggesting that they provide complementary information that can benefit individual downstream tasks.
These findings motivate learning to combine heterogeneous pretrained representations, rather than relying on any single source.
Recent studies have similarly explored combining pretrained geospatial representations for downstream EO tasks~\cite{van2026better,lyu2026ssdm,panangian2025location}.

A straightforward approach to such fusion is to concatenate features from different representations at corresponding locations~\cite{van2026better,zhang2023tale}.
When these representations are sampled on different spatial grids, their features are commonly resampled to a shared grid before fusion.
This establishes geometric alignment, but bilinear interpolation assigns weights according to sample positions rather than image content.
Near a field edge or tree crown, it can therefore mix features from different surfaces even when the boundary is visible in the high-resolution image.
The high-resolution image provides cues for selecting relevant evidence, allowing its local structure to guide both \emph{where to read} and \emph{which representation to use} at each prediction location.

We introduce \ourmodel{}, a lightweight image-guided framework for fusing heterogeneous frozen representations through cross-attention.
For each requested location, a \emph{query} combines local image guidance with features sampled from the pretrained sources and attends jointly to nearby tokens on their respective grids.
Image features also condition the \emph{keys}, so that cross-attention can relate the appearance at the prediction location to the visual context of candidate source cells.
A single normalization over these local windows allows sources and locations to be selected together.
The \emph{values} come from adapted pretrained features, giving each prediction access to complementary information through an image-dependent readout.
This design retains the sources on their own grids and produces task outputs directly at the requested coordinates.
With two sources and a linear prediction head, \ourmodel{} uses only about 0.26\,M trainable parameters, while the pretrained encoders remain frozen.

Across seven EO datasets spanning segmentation and regression, \ourmodel{} consistently improves over individual representations and simple concatenation, and outperforms established fusion operators on most evaluated tasks.
Comparisons with frozen multimodal GeoFMs further demonstrate the value of composing existing representations, accessing temporal and spectral context through ready-to-use embeddings without processing the raw satellite time series downstream.
These results show that a compact fusion model can make effective use of knowledge already present in independently pretrained sources.

Beyond these benchmarks, combining complementary representations also enables an alternative workflow for change detection, in which Earth embeddings serve as geographic priors. For building-damage assessment, we combine annual Earth embeddings with a single post-event VHR image, removing the need for a matching pre-event VHR acquisition. This workflow achieves strong performance and generalizes well to unseen disasters, with \ourmodel{} outperforming both the evaluated paired-image baselines and other fusion methods.

Our main contributions are:
\begin{itemize}
\item We introduce \ourmodel{}, a lightweight coordinate-based image-guided framework for heterogeneous representation fusion, using joint local attention to combine pretrained evidence directly across native spatial grids.
\item We demonstrate strong performance across diverse EO benchmarks spanning segmentation and regression, with consistent gains over single-source and concatenation baselines and leading results against established fusion operators and the evaluated frozen multimodal foundation models.
\item We further extend representation fusion to change detection, using annual Earth embeddings in place of a paired pre-event VHR image. In building-damage assessment, \ourmodel{} outperforms paired-image and fusion baselines and generalizes well to unseen disasters.
\end{itemize} 

\section{Related Work}
\label{sec:related}

\paragraph{Reusable geospatial representations.}
EO representation learning has expanded from models tailored to specific applications, such as land-cover mapping~\cite{audebert2018beyondrgb,robinson2019multiresolution}, crop identification~\cite{garnot2021panoptic}, and canopy-height estimation~\cite{fogel2025opencanopy}, to reusable foundation models for downstream transfer~\cite{zhu2024foundations}.
Pretraining draws on contrastive learning~\cite{jean2019tile2vec,manas2021seco,ayush2021geography}, masked reconstruction~\cite{cong2022satmae,reed2023scalemae,noman2024satmaepp}, and alternative objectives based on task labels~\cite{bastani2023satlaspretrain}, language and location~\cite{liu2024remoteclip,klemmer2025satclip}, or diffusion-based image generation~\cite{jia2025can}.
Multimodal pretraining combines optical and radar data~\cite{fuller2023croma} and incorporates high-resolution imagery and satellite time series~\cite{astruc2024omnisat,guo2024skysense}.
AnySat~\cite{astruc2025anysat}, TerraMind~\cite{jakubik2025terramind}, SkySense V2~\cite{zhang2025skysensev2}, and Copernicus-FM~\cite{wang2025copernicus} accommodate heterogeneous modalities and resolutions.
Embedding products further simplify reuse by distributing pretrained features as georeferenced data~\cite{earthembeddings}.
AlphaEarth Foundations~\cite{brown2025alphaearth}, TESSERA~\cite{feng2025tessera,feng2026tesserav2}, and OlmoEarth v1.3~\cite{tseng2026olmoearth} provide ready-to-use summaries of multisensor time series, giving downstream models temporal and spectral context without collecting or preprocessing raw observations.
These developments yield reusable but heterogeneous representations, whose retained information depends on training data, objectives, and architecture.
Diverse benchmarks and evaluation studies~\cite{lacoste2023geobench,pangaea,corley2026noone,gordon2026mmearthbench} examine transfer across tasks, sensing conditions, and regions, revealing task-dependent strengths without establishing a universally preferable representation.
These findings motivate our approach of combining existing representations rather than training another foundation model.

\paragraph{Representation fusion.}
Complementary information can be combined during representation learning, such as joint multimodal learning and multi-teacher distillation, or in downstream adaptation through direct composition of existing representations.
Joint multimodal learning trains modality branches alongside their fusion, such as optical--height integration~\cite{audebert2018beyondrgb} and aerial-image--time-series fusion~\cite{garioud2023flair}.
TokenFusion~\cite{wang2022tokenfusion}, CMX~\cite{zhang2023cmx}, and GeminiFusion~\cite{jia2024geminifusion} develop richer cross-modal interactions through token exchange, feature selection, or attention.
Multi-teacher distillation consolidates complementary knowledge into one encoder, as in AM-RADIO~\cite{ranzinger2024radio}, RADIOv2.5~\cite{heinrich2025radiov2}, UNIC~\cite{sariyildiz2024unic}, and dual-teacher EO distillation~\cite{Wolf_2026_CVPR}.
The resulting student replaces its teacher ensemble at inference.
Direct composition retains existing representations for downstream use.
Features are concatenated in A Tale of Two Features~\cite{zhang2023tale} and Better Together~\cite{van2026better}, mixed in MoF~\cite{tong2024eyes}, or aggregated with attention in ComBo~\cite{ramtoula2026fantastic} and ProxyCLIP~\cite{lan2024proxyclip}.
Cambrian-1~\cite{tong2024cambrian} uses local queries to aggregate multiple encoder grids into language-model inputs.
In EO, pretrained embeddings are also injected into trainable image networks, for example as structural and semantic priors for high-resolution segmentation in SSDM~\cite{lyu2026ssdm}, or as location conditions for satellite image super-resolution~\cite{panangian2025location}.
Our method follows direct composition and uses image-guided queries to jointly weight local evidence across heterogeneous native grids at geographic prediction locations.

\paragraph{Image-guided feature upsampling and coordinate-based decoding.}
Beyond combining representations, dense prediction requires mapping coarse features to fine spatial locations.
One line of work uses image structure to guide this mapping.
Classical examples are joint bilateral upsampling~\cite{kopf2007joint} and guided filtering~\cite{he2010guided}, and PixTransform~\cite{delutio2019pixtransform} learns a pixel-wise mapping from the guide image.
In encoder--decoder networks, SAPA~\cite{lu2022sapa} matches fine encoder features to local coarse decoder neighborhoods.
For pretrained visual features, FeatUp~\cite{fu2024featup} learns bilateral upsampling, FeatSharp~\cite{ranzinger2025featsharp} incorporates features extracted from image tiles, and Upsample Anything~\cite{seo2026upsampleanything} optimizes image-specific kernels using spatial and appearance cues.
Another line of work, coordinate-based decoding, makes output locations explicit.
LIIF~\cite{chen2021learning} queries local features for image reconstruction, IFA~\cite{hu2022ifa} aligns multilevel features at query coordinates, and PointRend~\cite{kirillov2020pointrend} and DPF~\cite{chen2023dpf} predict at selected image points.
Attention-based upsamplers bring the two lines closer, since their image-derived queries can be evaluated at any output resolution.
JAFAR~\cite{couairon2025jafar} aligns these queries with coarse feature keys, AnyUp~\cite{wimmer2026anyup} uses local window attention for feature-agnostic upsampling, and LoftUp~\cite{huang2025loftup} further adds coordinates to its queries.
These upsamplers provide task-agnostic spatial decoding of features from a single encoder. PinMix instead learns from downstream labels to jointly fuse and spatially decode features from multiple sources. We compare this joint approach with a two-stage alternative that upsamples each source using pretrained AnyUp before fusion (\cref{sec:exp_ablations} and the supplementary material).

\begin{figure*}[t]
    \centering
    \includegraphics[width=\textwidth]{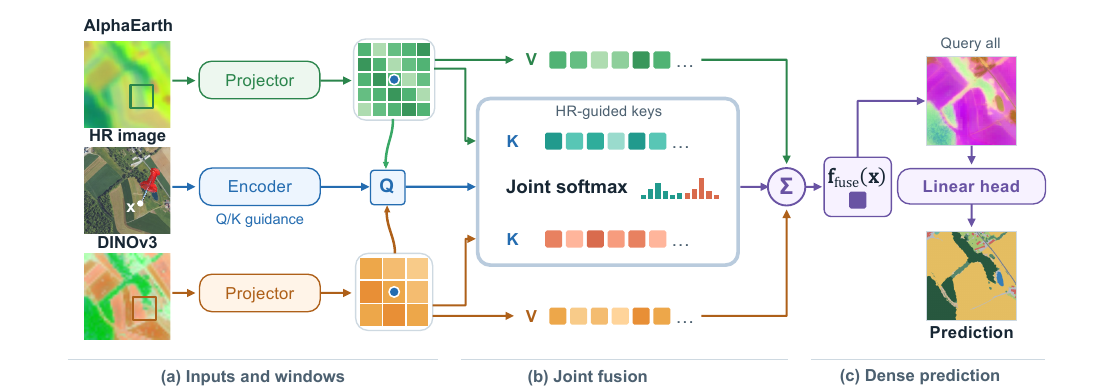}
    \caption{\textbf{Method overview of \ourmodel{}: Drop a pin, mix the representations.}
    Given a query location $\mathbf{x}$, PinMix draws complementary information from pretrained geospatial representations.
    (a) Frozen AlphaEarth and DINOv3 features are projected into a shared feature space, while a lightweight HR image encoder provides spatial guidance. Together, they form a location query, which is matched against nearby source tokens through image-guided keys.
    (b) Joint attention determines both which sources to use and which neighboring tokens are most relevant. Their values are aggregated into a fused feature $\mathbf{f}_{\mathrm{fuse}}(\mathbf{x})$.
    (c) By repeating this process at all desired output locations, PinMix produces dense fused features that a linear head maps to task predictions.}
    \label{fig:method_overview}
\end{figure*}

\section{Method}
\label{sec:method}

We consider pretrained representations that capture complementary information about a geographic scene: high-resolution visual features provide local spatial detail, while annual Earth embeddings encode multisensor observations over time. As illustrated in \cref{fig:method_overview}, \ourmodel{} combines these representations through image-guided attention over their native spatial grids. At each prediction location, a query is matched against nearby tokens from all sources, and joint attention determines their contributions to the fused feature (\cref{sec:method_fusion}). This location-wise formulation also enables training directly on sampled label positions without constructing a dense fused feature map (\cref{sec:method_prediction}).

\subsection{Problem Setting}
\label{sec:method_setting}

Let $I$ denote a georeferenced high-resolution image over a geographic region $\Omega\subset\mathbb R^2$. We consider a set of frozen pretrained feature sources $\{F_s\}_{s\in\mathcal S}$, each consisting of tokens $\mathbf f_{s,t}$, where $t$ indexes a spatial cell on source $s$'s native grid. The sources may have different feature dimensions and spatial resolutions. Our goal is to obtain a task-specific fused feature $\mathbf f_{\mathrm{fuse}}(\mathbf x)\in\mathbb R^d$ at any requested location $\mathbf x\in\Omega$. Geographic alignment allows us to associate each location with the corresponding image content and source features without requiring a common spatial grid.

Our primary setting combines annual AlphaEarth embeddings on a 10\,m grid~\cite{brown2025alphaearth} and satellite-pretrained DINOv3 features, whose spatial grid is determined by the input image resolution and the model's patch stride~\cite{simeoni2025dinov3,dinov3_vitl16_sat493m_hf}. The sources generally correspond to the same observation period, except for building-damage assessment, where annual embeddings from before the event are combined with post-event imagery (\cref{sec:exp_change}). All pretrained representations remain frozen, while the fusion module and task head are trained for each downstream task.

\subsection{Image-Guided Multi-Source Fusion}
\label{sec:method_fusion}

\paragraph{Location queries.}
For each prediction location $\mathbf x$, we construct a query from local image guidance and pretrained source features. A lightweight image encoder $\psi_I$ extracts spatial cues from the input image, while source-specific mappers $\psi_s$ project pretrained features into a shared feature space. The query is formed as
\begin{equation}
\mathbf q_{\mathbf x}
=
\underbrace{\psi_I(\mathbf i_{\mathbf x})}_{\text{image guidance}}
+
\underbrace{
\psi_q\left(
[\psi_s(\mathbf f_s(\mathbf x))]_{s\in\mathcal S}
\right)
}_{\text{multi-source context}},
\label{eq:method_query}
\end{equation}
where $\mathbf i_{\mathbf x}$ denotes image content around $\mathbf x$, and $\mathbf f_s(\mathbf x)$ denotes the corresponding source feature. Source descriptors are obtained by bilinear interpolation of the mapped feature grids, and $\psi_q$ combines them into a query descriptor. The image term provides local spatial guidance, while the source term captures the pretrained context at the target location.

\paragraph{Source keys and values.}
Each source token is associated with an image-guided key:
\begin{equation}
\mathbf k_{s,t}
=
\psi_s(\mathbf f_{s,t})
+
\psi_{I,s}(\mathbf i_{s,t}),
\label{eq:method_key}
\end{equation}
where $\mathbf i_{s,t}$ denotes the image evidence associated with token $t$, obtained by pooling image guidance over its geographic footprint. The source-specific image projection is absorbed into $\psi_{I,s}$. Combining image guidance with pretrained features allows matching to consider both spatial appearance and source content.

The corresponding value $\mathbf v_{s,t}$ is obtained by applying lightweight local refinement to the mapped source features $\psi_s(\mathbf f_{s,t})$. Unlike keys, values do not incorporate image guidance directly.

\paragraph{Joint local matching and fusion.}
For each query location $\mathbf x$, we gather nearby tokens within a local window $\mathcal T_s(\mathbf x)\subset\mathbb N^2$ on each source's native grid. Window sizes are adapted to the spatial resolution of each source to cover approximately the same geographic extent. By default, we use an extent of about 70\,m per side, corresponding to a $7\times7$ window for AlphaEarth.

We compute attention jointly over all candidate tokens rather than independently within each source. For one attention head, the weights are
\begin{equation}
\alpha_{s,t}(\mathbf x)
=
\operatorname{softmax}_{s,t}
\left(
\frac{\mathbf q_{\mathbf x}^{\top}\mathbf k_{s,t}}{\sqrt{d_h}}
-
\log|\mathcal T_s(\mathbf x)|
\right),
\label{eq:method_attention}
\end{equation}
where $d_h$ is the dimension of each attention head, and the softmax runs over all valid source--token pairs. Here, $|\mathcal T_s(\mathbf x)|$ is the number of candidate tokens from source $s$ at location $\mathbf x$. Subtracting its logarithm from the attention scores compensates for differences in token counts, preventing a source with a denser grid from receiving more total attention simply because it contributes more candidates.

The attention output is
\begin{equation}
\mathbf r_{\mathbf x}
=
\sum_{s\in\mathcal S}
\sum_{t\in\mathcal T_s(\mathbf x)}
\alpha_{s,t}(\mathbf x)\,\mathbf v_{s,t},
\label{eq:method_fused}
\end{equation}
where $\mathbf v_{s,t}$ is the refined source value. Joint attention determines both which sources contribute and which spatial tokens are selected within each source. Outputs from multiple attention heads are concatenated and processed by a lightweight residual block to obtain $\mathbf f_{\mathrm{fuse}}(\mathbf x)$. A linear task head then produces the prediction at $\mathbf x$.

\subsection{Training and Inference}
\label{sec:method_prediction}

\paragraph{Query-wise training.}

Because \ourmodel{} produces predictions at queried coordinates, we train it directly on a subset of labeled locations. For each crop, we randomly sample valid labeled pixel centers as queries. The image guidance and mapped source features are computed once per crop and reused across queries, while local attention and task predictions are evaluated only at the sampled locations.
We minimize the average task loss over these predictions, using cross-entropy for multiclass segmentation, binary cross-entropy for binary or multi-label prediction, and absolute error for regression.
Evaluating fusion and prediction only at sampled locations avoids constructing a dense fused feature map during training, reducing computation and memory for high-resolution targets.

\paragraph{Inference.}
At inference, the model makes predictions at arbitrary geographic locations.
For dense prediction tasks, we query all pixel centers on the desired output grid.
Further implementation details are provided in the supplementary material.
\section{Experiments}
\label{sec:experiments}
\paragraph{Datasets and representations.}
\label{sec:exp_setup}
We evaluate \ourmodel{} on seven dense-prediction benchmarks covering tasks with different demands on spatial detail and multisensor context. PASTIS-HD~\cite{garnot2021panoptic,astruc2024omnisat} evaluates crop-type segmentation; AI4Boundaries~\cite{dandrimont2023ai4boundaries} evaluates field delineation; Chesapeake~\cite{claggett2025chesapeake} and m-FLAIR-2~\cite{garioud2023flair,simumba2026geobench2} cover land-cover mapping; S2NAIP-Urban~\cite{allenai2023s2naip} evaluates urban multi-label segmentation; SpaceNet~7~\cite{vanetten2021spacenet} measures building segmentation; and Open-Canopy-Small~\cite{sharma2026vhrbench,fogel2025opencanopy} evaluates canopy-height regression. We additionally study building-damage assessment on xBD~\cite{gupta2019xbd,dietrich2025xbds12} (\cref{sec:exp_change}). All datasets provide georeferenced imagery and labels, while their native image and target resolutions vary. From each region, we use 64-dimensional annual AlphaEarth embeddings~\cite{brown2025alphaearth} on a 10\,m grid and frozen satellite-pretrained DINOv3 ViT-L/16 features~\cite{simeoni2025dinov3,dinov3_vitl16_sat493m_hf} extracted from the available RGB image. We select embedding years according to image or label timing where possible, with a separate temporal protocol for disaster mapping. Dataset subsets, preprocessing, and splits are specified in the supplementary material.

\paragraph{Baselines and evaluation.}
We first probe AlphaEarth (AE) and DINOv3 (D) individually, to establish each representation's task-specific strengths. 
We then compare five fusion baselines.
All baselines use the 10\,m AlphaEarth grid, with DINOv3 features bilinearly resampled to it.
Concat stacks source features; late fusion combines separate linear-head outputs using a single learned global weight; gated fusion mixes projected features using weights that vary by location and channel.
We also adapt GeminiFusion~\cite{jia2024geminifusion}, which combines spatial self-attention with cross-modal attention between corresponding locations, and CMX~\cite{zhang2023cmx}, which uses channel and spatial weights to refine both sources before cross-attention fusion.
The single-source probes use only their respective frozen representations. For the fusion comparison, all methods additionally receive RGB through independently trained image encoders of matched architecture, giving them access to the same image information as \ourmodel{}.
The five baselines concatenate RGB features at decoding; gated fusion also uses them to predict its gates.
Their predictions are bilinearly upsampled to label resolution and supervised at dense labeled pixels, whereas \ourmodel{} is trained at sampled query locations.
All methods use linear task heads and the same optimization settings.
Baseline adaptation details are provided in the supplementary material.
We report mIoU for segmentation, building IoU for SpaceNet~7, and MAE for canopy height, complemented by boundary scores where relevant.
Results are means and sample standard deviations over three seeds unless stated otherwise.

\paragraph{Implementation details.}
The image encoder consists of convolutional layers and ConvNeXt-style residual blocks~\cite{liu2022convnet}, followed by separate $1\times1$ convolutions that produce the image terms of the query and of each source's keys. The source mappers $\psi_s$ project the source features to $d=128$ channels. Attention uses four heads with $d_h=32$, values are refined by a $3\times3$ depthwise convolution and a small MLP, and the residual block after attention has 128 hidden units. With a linear head, \ourmodel{} has about 0.26\,M trainable parameters. All methods in the main fusion comparison are trained with AdamW (learning rate $10^{-3}$, weight decay $0.01$) and cosine decay for 40 epochs, with a batch size of eight crops and validation-based checkpoint selection. \ourmodel{} is supervised at 8,192 sampled label coordinates per crop and evaluated densely on the native label grid. Further details are in the supplement, and code will be released.

\begin{table*}[t]
\centering
\caption{\textbf{Comparison of frozen-source probes and multi-source fusion.} The AlphaEarth-only and DINOv3-only probes use their respective frozen features; fusion methods receive both sources and the same RGB image with matched encoder architectures. All methods use linear prediction heads. Results are mean $\pm$ sample SD over three seeds (IoU in \%, MAE in m). Parameter counts exclude frozen backbones and are measured in the Open-Canopy configuration. Best and second-best means are \textbf{bold} and \underline{underlined}; results within one SD of the best are treated as \textbf{ties}. OC-S: Open-Canopy-Small; AI4B: AI4Boundaries; Ches.: Chesapeake; S2NAIP-U: S2NAIP-Urban.}
\label{tab:main_results}
\begingroup\small
\setlength{\tabcolsep}{2pt}
\begin{fullwidthtabular}{\textwidth}{lrrrrrrrr}
\toprule
Method & Trainable & OC-S & PASTIS-HD &  AI4B & Ches. & S2NAIP-U & SpaceNet7 & m-FLAIR-2 \\
 & params. (K) & MAE (m)$\downarrow$ & mIoU$\uparrow$ & mIoU$\uparrow$ & mIoU$\uparrow$ & mIoU$\uparrow$ & IoU$\uparrow$ & mIoU$\uparrow$ \\
\midrule
AlphaEarth only~\cite{brown2025alphaearth} & 0.19 & $4.29{\scriptscriptstyle\,\pm0.01}$ & $42.20{\scriptscriptstyle\,\pm0.11}$ & $51.13{\scriptscriptstyle\,\pm0.06}$ & $29.50{\scriptscriptstyle\,\pm0.43}$ & $6.77{\scriptscriptstyle\,\pm1.25}$ & $25.01{\scriptscriptstyle\,\pm1.59}$ & $32.71{\scriptscriptstyle\,\pm0.08}$ \\
DINOv3 only~\cite{simeoni2025dinov3,dinov3_vitl16_sat493m_hf} & 3.07 & $4.19{\scriptscriptstyle\,\pm0.00}$ & $30.87{\scriptscriptstyle\,\pm0.11}$ & $57.31{\scriptscriptstyle\,\pm0.15}$ & $34.40{\scriptscriptstyle\,\pm0.34}$ & $20.87{\scriptscriptstyle\,\pm0.32}$ & $29.36{\scriptscriptstyle\,\pm0.13}$ & $53.38{\scriptscriptstyle\,\pm0.39}$ \\
\midrule
Concat & 49.54 & $3.43{\scriptscriptstyle\,\pm0.02}$ & $48.76{\scriptscriptstyle\,\pm0.22}$ & $60.93{\scriptscriptstyle\,\pm0.14}$ & $35.92{\scriptscriptstyle\,\pm0.22}$ & $22.53{\scriptscriptstyle\,\pm0.07}$ & $36.73{\scriptscriptstyle\,\pm0.88}$ & $53.44{\scriptscriptstyle\,\pm0.47}$ \\
Late fusion & 49.73 & $3.44{\scriptscriptstyle\,\pm0.02}$ & $48.88{\scriptscriptstyle\,\pm0.04}$ & $61.14{\scriptscriptstyle\,\pm0.27}$ & $35.38{\scriptscriptstyle\,\pm0.89}$ & $23.72{\scriptscriptstyle\,\pm0.77}$ & $37.48{\scriptscriptstyle\,\pm0.21}$ & $53.98{\scriptscriptstyle\,\pm0.24}$ \\
Gated fusion & 243.78 & $3.07{\scriptscriptstyle\,\pm0.01}$ & $51.86{\scriptscriptstyle\,\pm0.43}$ & $\underline{62.00}{\scriptscriptstyle\,\pm0.30}$ & $36.03{\scriptscriptstyle\,\pm0.52}$ & $25.90{\scriptscriptstyle\,\pm0.91}$ & $\mathbf{40.70}{\scriptscriptstyle\,\pm0.39}$ & $54.25{\scriptscriptstyle\,\pm0.37}$ \\
GeminiFusion~\cite{jia2024geminifusion} & 1,483.59 & $\underline{3.04}{\scriptscriptstyle\,\pm0.02}$ & $\underline{56.49}{\scriptscriptstyle\,\pm0.45}$ & $58.61{\scriptscriptstyle\,\pm1.05}$ & $\underline{36.61}{\scriptscriptstyle\,\pm0.41}$ & $\underline{28.42}{\scriptscriptstyle\,\pm1.48}$ & $39.36{\scriptscriptstyle\,\pm0.66}$ & $53.51{\scriptscriptstyle\,\pm0.30}$ \\
CMX~\cite{zhang2023cmx} & 895.17 & $3.05{\scriptscriptstyle\,\pm0.03}$ & $55.82{\scriptscriptstyle\,\pm0.60}$ & $\mathbf{63.45}{\scriptscriptstyle\,\pm0.33}$ & $36.14{\scriptscriptstyle\,\pm1.07}$ & $27.56{\scriptscriptstyle\,\pm2.26}$ & $\underline{40.03}{\scriptscriptstyle\,\pm0.44}$  & $\underline{54.92}{\scriptscriptstyle\,\pm0.36}$ \\
\midrule
\ourmodel{} & 258.69 & $\mathbf{2.91}{\scriptscriptstyle\,\pm0.02}$ & $\mathbf{57.20}{\scriptscriptstyle\,\pm0.09}$ & $\mathbf{63.41}{\scriptscriptstyle\,\pm0.22}$ & $\mathbf{38.64}{\scriptscriptstyle\,\pm0.10}$ & $\mathbf{30.21}{\scriptscriptstyle\,\pm1.04}$ &$\mathbf{40.58}{\scriptscriptstyle\,\pm0.29}$& $\mathbf{55.22}{\scriptscriptstyle\,\pm0.25}$ \\
\bottomrule
\end{fullwidthtabular}
\endgroup
\end{table*}

\subsection{Main Results}
\label{sec:exp_main}

\Cref{tab:main_results} first highlights the different strengths of the frozen sources. On PASTIS-HD, AlphaEarth reaches 42.20\% mIoU compared with 30.87\% for DINOv3, consistent with crop classification benefiting from observations beyond a single RGB acquisition. The pattern reverses on Open-Canopy-Small, where DINOv3 gives lower MAE (4.19\,m versus 4.29\,m), and on fine-scale land-cover and urban mapping tasks. These complementary strengths suggest the potential benefits of combining the two representations.

Indeed, simple concatenation already outperforms both single-source probes across all datasets. Because the main fusion models also receive RGB guidance, we separately verify in~\cref{tab:unguided_controls} that concatenating AE and D improves over the stronger single source even without additional RGB input. More expressive fusion operators bring further improvements on several tasks.
Among methods with matched RGB access, \ourmodel{} achieves the best or tied-best result on all seven benchmarks.
The gains are particularly clear on Open-Canopy-Small, PASTIS-HD, and Chesapeake, where it reaches 2.91\,m MAE, 57.20\% mIoU, and 38.64\% mIoU, respectively.

These results indicate that \ourmodel{} can make effective use of the two frozen representations across substantially different tasks, although the benefit relative to other learned fusion operators is task dependent. It does so with approximately 0.26\,M trainable parameters in the Open-Canopy-Small configuration, compared with 0.90\,M for CMX and 1.48\,M for GeminiFusion.

\subsection{Fusion for Change Detection}
\label{sec:exp_change}
The experiments above fuse representations that describe the same observation period.
We next examine whether fusion can also combine sources from different periods, which makes it applicable to change detection.
We study this on building-damage assessment, which typically uses paired pre- and post-event imagery to identify changes caused by disasters~\cite{daudt2018fully,gupta2019xbd}. Such pairs require retrieving a matching pre-event acquisition. We instead combine annual AlphaEarth embeddings from before the event with a single post-event VHR image.
Here, annual Earth embeddings summarize the pre-event state of the site from multisensor time series, while the post-event image captures fine-scale damage. Their fusion offers an alternative input setting without requiring a matching pre-event VHR image.

We evaluate this setting on xBD~\cite{gupta2019xbd}, following the data and evaluation protocol of~\cite{dietrich2025xbds12}. We exclude the two pre-2017 events for which AlphaEarth embeddings are unavailable, retaining 14 events, and hold out entire disasters to evaluate generalization to unseen events. \ourmodel{} combines AlphaEarth embeddings with DINOv3 features extracted from the post-event RGB image, which also provides image guidance. For comparison, we retrain two Siamese U-Net baselines using the implementation from~\cite{dietrich2025xbds12}, with paired pre- and post-event Sentinel-1/2 or VHR imagery. We also evaluate gated fusion, which performs competitively among the fusion methods tested and has a trainable parameter count comparable to \ourmodel{}. All methods use identical data splits; embedding-year selection and training details are provided in the supplementary material.

\begin{figure}[t]
    \centering
    \includegraphics[width=\columnwidth]{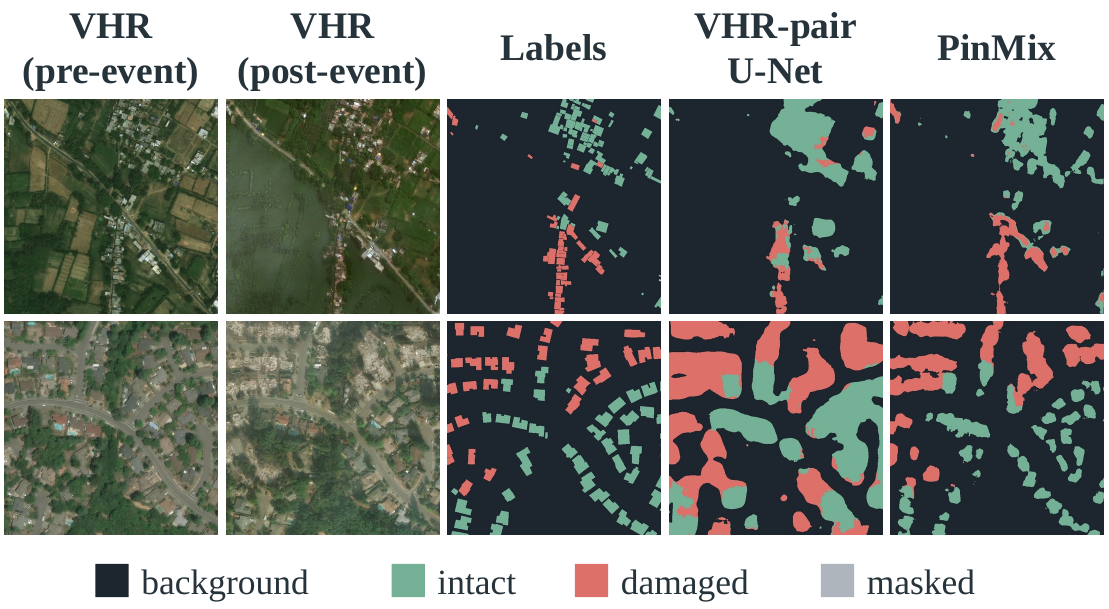}
    \caption{\textbf{Example predictions of building-damage assessment on held-out xBD events~\cite{gupta2019xbd}.} Pre-event VHR images are shown for reference only and are not used by \ourmodel{}. Top: flooding in Nepal submerges a road while the village remains intact. Bottom: damaged and intact homes after the Santa Rosa wildfire. \ourmodel{} more accurately distinguishes damaged from intact buildings.}
    \label{fig:qualitative_xbd}
\end{figure}

As shown in \cref{tab:xbd_damage}, both fusion models outperform the paired-image baselines on held-out disaster events without using any pre-event VHR image. This demonstrates the effectiveness of combining annual embeddings with a single post-event VHR image for damage assessment on unseen disasters. 
Compared with the VHR-pair baseline, PinMix improves localization F1 from 55.4\% to 63.6\% and damage F1 from 74.72\% to 84.32\%.
With the same inputs and a similar number of parameters, PinMix also achieves higher mean localization and composite F1 than gated fusion, suggesting that image-guided local selection is beneficial at the building scale.
\Cref{fig:qualitative_xbd} provides qualitative examples.

\begin{table}[t]
\centering
\caption{\textbf{Building-damage assessment on held-out xBD events~\cite{gupta2019xbd}.} Siamese baselines use paired pre- and post-event Sentinel-1/2 or VHR images. Gated fusion and \ourmodel{} combine annual AlphaEarth embeddings with DINOv3 features and RGB guidance from a single post-event VHR image. F1 scores are percentages.}
\label{tab:xbd_damage}
\begingroup\footnotesize
\setlength{\tabcolsep}{2pt}
\begin{fullwidthtabular}{\columnwidth}{llrrr}
\toprule
 & & \multicolumn{3}{c}{Event-based split} \\
\cmidrule(l){3-5}
Model & Inputs & $F1_{\rm loc}\uparrow$ & $F1_{\rm dmg}\uparrow$ & $F1_{\rm comp}\uparrow$ \\
\midrule
\shortstack[l]{Siamese\\U-Net} & \shortstack[l]{S1/S2\\pre + post} & $43.60{\scriptscriptstyle\,\pm1.18}$ & $69.31{\scriptscriptstyle\,\pm0.97}$ & $61.60{\scriptscriptstyle\,\pm0.75}$ \\
\shortstack[l]{Siamese\\U-Net} & \shortstack[l]{VHR\\pre + post} & $55.40{\scriptscriptstyle\,\pm1.02}$ & $74.72{\scriptscriptstyle\,\pm2.84}$ & $68.92{\scriptscriptstyle\,\pm2.11}$ \\
\midrule
\shortstack[l]{Gated\\fusion} & \shortstack[l]{AE + VHR\\post} & $61.56{\scriptscriptstyle\,\pm0.99}$ & { $81.65{\scriptscriptstyle\,\pm2.01}$} & $75.62{\scriptscriptstyle\,\pm1.67}$ \\
\ourmodel{} & \shortstack[l]{AE + VHR\\post} & {\boldmath $63.60{\scriptscriptstyle\,\pm0.79}$} & \boldmath $84.32{\scriptscriptstyle\,\pm1.49}$ & {\boldmath $78.10{\scriptscriptstyle\,\pm0.86}$} \\
\bottomrule
\end{fullwidthtabular}
\endgroup
\end{table}

\subsection{Comparison with Multimodal GeoFMs}
\label{sec:exp_gfm}

\looseness=-1
Having demonstrated the effectiveness of fusing independently pretrained representations, we next ask how this approach compares with multimodal GeoFMs that learn joint representations during pretraining. Such models integrate information from high-resolution imagery and multisensor time series, but extracting their features requires access to and processing of the underlying observations. In contrast, our approach combines pretrained high-resolution visual features with readily available Earth embeddings, which provide multisensor temporal and spectral context without requiring the raw satellite time series at the downstream stage.

To investigate this question, we compare \ourmodel{} with AnySat~\cite{astruc2025anysat} and UniverSat~\cite{perron2026universat} on PASTIS-HD~\cite{astruc2024omnisat}. Both GeoFMs receive high-resolution SPOT imagery (supplied on a 1\,m grid) and Sentinel-1/2 time series, and their frozen representations are evaluated using linear probes. Our method instead combines DINOv3 features extracted from SPOT imagery with precomputed AlphaEarth embeddings.

As shown in \cref{tab:gfm_results}, \ourmodel{} achieves 57.20\% mIoU, outperforming UniverSat (51.81\%) and AnySat (30.91\%). It also obtains higher boundary mIoU (31.08\% versus 24.17\% and 14.62\%, respectively). These results demonstrate that our method can effectively leverage complementary pretrained representations, achieving stronger performance than the evaluated multimodal GeoFMs while avoiding the need to retrieve and process raw satellite time series for downstream inference. This highlights a promising way to make better use of readily available Earth embeddings for high-resolution mapping.
\begin{table}[t]
\centering
\caption{\textbf{Frozen-representation comparisons on PASTIS-HD~\cite{astruc2024omnisat}.} AnySat~\cite{astruc2025anysat} and UniverSat~\cite{perron2026universat} are probed from features computed using SPOT imagery and Sentinel-1/2 time series; \ourmodel{} combines DINOv3 features from SPOT imagery with precomputed AlphaEarth embeddings. Linear heads are used throughout.}
\label{tab:gfm_results}
\begingroup\small
\setlength{\tabcolsep}{2pt}
\begin{fullwidthtabular}{\columnwidth}{lllr}
\toprule
Model & Inputs & mIoU$\uparrow$ & \mbox{Boundary mIoU$\uparrow$} \\
\midrule
\shortstack[l]{AnySat\\\cite{astruc2025anysat}} & \shortstack[l]{SPOT, S1,\\S2 series} & $30.91{\scriptscriptstyle\,\pm0.10}$ & $14.62{\scriptscriptstyle\,\pm0.15}$ \\
\shortstack[l]{UniverSat\\\cite{perron2026universat}} & \shortstack[l]{SPOT, S1,\\S2 series} & $51.81{\scriptscriptstyle\,\pm0.17}$ & $24.17{\scriptscriptstyle\,\pm0.12}$ \\
\midrule
\ourmodel{} & SPOT, AE, D & $\mathbf{57.20}{\scriptscriptstyle\,\pm0.09}$ & $\mathbf{31.08}{\scriptscriptstyle\,\pm0.32}$ \\
\bottomrule
\end{fullwidthtabular}
\endgroup
\end{table}

\subsection{Varying Representation Sources}
\label{sec:exp_third}

We next examine whether the same fusion mechanism remains effective across different combinations of pretrained sources.
\vspace{-0.5em}
\paragraph{Replacing the Earth embedding.}
\looseness=-1
We replace AlphaEarth with TESSERA v1~\cite{feng2025tessera} on two datasets with contrasting source strengths: PASTIS-HD, where Earth embeddings are stronger, and Chesapeake, where DINOv3 is stronger. We retrain with the same crops, splits, DINOv3 features, and training recipe, adjusting only the embedding adapter's input width from 64 (AlphaEarth) to 128 (TESSERA v1). With TESSERA, \ourmodel{} reaches 65.06\% and 37.76\% mIoU, exceeding concatenation by 4.80 and 2.30 points, respectively (\cref{tab:tessera}). 
The consistent gains indicate that the benefit of our model extends beyond AlphaEarth.

\begin{table}[t]
\centering
\caption{\textbf{Fusion with different Earth embeddings.} Fusion combines AlphaEarth or TESSERA v1~\cite{feng2025tessera} with the same DINOv3 features. All methods use linear heads; scores are mIoU (\%).}
\label{tab:tessera}

\begingroup\footnotesize
\setlength{\tabcolsep}{3pt}
\begin{fullwidthtabular}{\columnwidth}{lrrrr}
\toprule
 & \multicolumn{2}{c}{PASTIS-HD} & \multicolumn{2}{c}{Chesapeake} \\
\cmidrule(l){2-3}\cmidrule(l){4-5}
Method & AlphaEarth & TESSERA v1 & AlphaEarth & TESSERA v1 \\
\midrule
Earth emb. only & $42.20{\scriptscriptstyle\,\pm0.11}$ & $58.83{\scriptscriptstyle\,\pm0.06}$ & $29.50{\scriptscriptstyle\,\pm0.43}$ & $28.43{\scriptscriptstyle\,\pm0.27}$ \\
Concat & $48.76{\scriptscriptstyle\,\pm0.22}$ & $60.26{\scriptscriptstyle\,\pm0.34}$ & $35.92{\scriptscriptstyle\,\pm0.22}$ & $35.46{\scriptscriptstyle\,\pm0.20}$ \\
\midrule
\ourmodel{} & $\mathbf{57.20}{\scriptscriptstyle\,\pm0.09}$ & $\mathbf{65.06}{\scriptscriptstyle\,\pm0.81}$ & $\mathbf{38.64}{\scriptscriptstyle\,\pm0.10}$ & $\mathbf{37.76}{\scriptscriptstyle\,\pm1.52}$ \\
\bottomrule
\end{fullwidthtabular}
\endgroup
\end{table}

\vspace{-0.5em}
\paragraph{Adding a third representation.}
Other pretrained representations may offer complementary information for specific tasks.
We further incorporate frozen SAM~2 features~\cite{ravi2024sam2} for field delineation on AI4Boundaries~\cite{dandrimont2023ai4boundaries}, where object-level structure and boundaries are particularly relevant. SAM features are integrated through an additional source-specific adapter and key--value branch.
As shown in \cref{tab:third_source}, adding SAM features improves mIoU from 63.41\% to 64.08\% and boundary-class IoU from 25.96\% to 27.36\%. The larger boundary gain suggests that SAM features contribute useful structural information for field delineation. 

Together, these results show that \ourmodel{} can accommodate alternative or additional pretrained sources to suit different tasks, without changing its fusion mechanism.

\begin{table}[t]
\centering
\caption{\textbf{Effect of adding frozen SAM~2~\cite{ravi2024sam2} features on AI4Boundaries~\cite{dandrimont2023ai4boundaries}.} The same joint fusion rule combines AlphaEarth and DINOv3, with or without a trained SAM source branch. Boundary IoU measures the boundary class. The SAM-mask-only row is a diagnostic using oracle ground-truth majority-class assignments, not a directly comparable deployable baseline.}
\label{tab:third_source}

\begingroup\small
\setlength{\tabcolsep}{2pt}
\begin{fullwidthtabular}{\columnwidth}{lrr}
\toprule
Method / sources & mIoU$\uparrow$ & Boundary IoU$\uparrow$ \\
\midrule
SAM~2 masks$^{\dagger}$ & $56.30$ & $12.26$ \\
\midrule
\ourmodel{}  (AE, D) & $63.41{\scriptscriptstyle\,\pm0.22}$ & $25.96{\scriptscriptstyle\,\pm0.69}$ \\
\ourmodel{}  (AE, D, SAM~2) & $\mathbf{64.08}{\scriptscriptstyle\,\pm0.22}$ & $\mathbf{27.36}{\scriptscriptstyle\,\pm0.45}$ \\
\bottomrule
\end{fullwidthtabular}
\endgroup
\end{table}

\subsection{Ablation Studies}
\label{sec:exp_ablations}

\paragraph{Guided single-source readout.}
To distinguish the effects of image-guided readout and multi-source fusion, we apply the guided reader to each source separately (\cref{tab:component_ablations} (A)).
This substantially improves performance over the corresponding single-source probe. 
For example, on Open-Canopy-Small, MAE decreases from 4.29 to 3.17\,m for AlphaEarth and from 4.19 to 3.19\,m for DINOv3. This suggests that high-resolution image guidance helps identify spatially relevant source features, particularly where coarse feature grids cannot capture fine-scale structures and boundaries. Combining both sources in \ourmodel{} brings further gains, reducing Open-Canopy-Small MAE to 2.91\,m and improving PASTIS-HD mIoU from 55.68\% to 57.20\% over the stronger guided single-source result.
To test whether a pretrained image-guided feature upsampler can offer similar gains and replace the learned guidance, we also explore using AnyUp~\cite{wimmer2026anyup} to upsample each source separately before fusion, but find it less effective in our setting. On Chesapeake, this yields 33.37\% mIoU, underperforming both the bilinear concatenation baseline (35.92\%) and PinMix (38.64\%); further analysis is provided in the supplementary material.

\vspace{-1em}
\paragraph{Fusion components.}
We next examine the fusion components (\cref{tab:component_ablations} (B)). Image guidance has the largest overall impact: removing it increases Open-Canopy-Small MAE from 2.91 to 3.55\,m and reduces Chesapeake and PASTIS-HD mIoU by 2.75 and 1.40 points, respectively. Joint attention improves Open-Canopy and Chesapeake, although separate source-wise normalization performs slightly better on PASTIS-HD. Token-count correction and local value refinement provide additional improvements, particularly on the segmentation tasks.

\vspace{-1em}
\paragraph{Sensitivity analyses.}
\ourmodel{} is robust to the attention window size and to spatial misregistration of the Earth embedding.
The default 70\,m window is the best or close to the best on all three datasets, and shifting the embedding by 20\,m, i.e., two AlphaEarth cells, changes mIoU by less than 3\% without altering the ranking of methods.
See \cref{sec:supp_sensitivity} for details.

\begin{table}[t]
\centering

\caption{\textbf{Ablations}. \looseness=-1  We compare guided single-source readout with multi-source fusion, and study the effect of image guidance, joint softmax, token-count correction, and value context.} \looseness=-1
\label{tab:component_ablations}

\vspace{-0.5em}
\begingroup\footnotesize
\setlength{\tabcolsep}{2pt}
\begin{fullwidthtabular}{\columnwidth}{lrrr}
\toprule
Variant & OC-S & Ches. & PASTIS-HD \\
 & MAE (m)$\downarrow$ & mIoU$\uparrow$ & mIoU$\uparrow$ \\
\midrule
\rowcolor{gray!12}\multicolumn{4}{l}{\textit{A. Source-wise guided readout}} \\
AE-only & $4.29{\scriptscriptstyle\,\pm0.01}$ & $29.50{\scriptscriptstyle\,\pm0.43}$ & $42.20{\scriptscriptstyle\,\pm0.11}$ \\
AE-guided only & $3.17{\scriptscriptstyle\,\pm0.04}$ & $33.62{\scriptscriptstyle\,\pm0.41}$ & $55.68{\scriptscriptstyle\,\pm0.50}$ \\
D-only & $4.19{\scriptscriptstyle\,\pm0.00}$ & $34.40{\scriptscriptstyle\,\pm0.34}$ & $30.87{\scriptscriptstyle\,\pm0.11}$ \\
D-guided only & $3.19{\scriptscriptstyle\,\pm0.02}$ & $38.25{\scriptscriptstyle\,\pm0.41}$ & $35.99{\scriptscriptstyle\,\pm0.24}$ \\
\midrule
\rowcolor{gray!12}\multicolumn{4}{l}{\textit{B. Fusion component ablations}} \\
w/o image guidance & $3.55{\scriptscriptstyle\,\pm0.01}$ & $35.89{\scriptscriptstyle\,\pm0.69}$ & $55.80{\scriptscriptstyle\,\pm0.82}$ \\
w/o joint softmax & $3.04{\scriptscriptstyle\,\pm0.03}$ & $37.24{\scriptscriptstyle\,\pm0.72}$ & $\mathbf{57.64}{\scriptscriptstyle\,\pm0.35}$ \\
w/o token correction & $\mathbf{2.89}{\scriptscriptstyle\,\pm0.04}$ & $37.69{\scriptscriptstyle\,\pm0.42}$ & $56.74{\scriptscriptstyle\,\pm0.38}$ \\
w/o value context & $2.95{\scriptscriptstyle\,\pm0.04}$ & $37.37{\scriptscriptstyle\,\pm0.35}$ & $56.63{\scriptscriptstyle\,\pm0.20}$ \\
\midrule
Ours & $\mathbf{2.91}{\scriptscriptstyle\,\pm0.02}$ & $\mathbf{38.64}{\scriptscriptstyle\,\pm0.10}$ & $57.20{\scriptscriptstyle\,\pm0.09}$ \\
\bottomrule
\end{fullwidthtabular}
\endgroup
\end{table}

\section{Conclusion}
\label{sec:conclusion}

We presented \ourmodel{}, a lightweight framework that reads and fuses complementary pretrained geospatial representations on their native grids through image-guided local attention. Experiments across tasks and source combinations demonstrate the benefits of learning where to read and how to combine evidence. The change-detection study also illustrates how complementary representations can support prediction without paired VHR acquisitions.

Future work could make fusion aware of why sources disagree, helping distinguish genuine landscape change from observation errors. More broadly, we envision a reusable fusion interface that combines representations of diverse geospatial data, including imagery, point clouds, and vectors, through geographic queries while preserving each source's native geometry.

{
    \small
    \bibliographystyle{ieeenat_fullname}
    \bibliography{main}
}

\twocolumn[{%
    \centering
    \Large\bfseries Appendix\par
    \vspace{1em}
}]
\raggedbottom
\linespread{.95}\selectfont
\setlength{\dbltextfloatsep}{13pt plus 2pt minus 2pt}
\renewcommand{\theHsection}{supp.\Alph{section}}
\setcounter{figure}{0}
\setcounter{table}{0}
\renewcommand{\thefigure}{S\arabic{figure}}
\renewcommand{\thetable}{S\arabic{table}}
\renewcommand{\theHfigure}{S\arabic{figure}}
\renewcommand{\theHtable}{S\arabic{table}}
\setcounter{section}{0}
\renewcommand{\thesection}{\Alph{section}}
\begin{table*}[!b]
\centering
\caption{The seven main evaluation datasets and the additional damage-assessment dataset. The Image and Label columns give the ground pixel size after preprocessing; the DINO column gives the ground side length of the $16\times16$-pixel image patch corresponding to each token. Split counts refer to input tiles. AlphaEarth embeddings have a 10\,m grid spacing.}
\label{tab:datasets}
\begingroup\small
\setlength{\tabcolsep}{4pt}
\begin{fullwidthtabular}{\textwidth}{lllrrrr}
\toprule
Dataset & Task (classes) & Region & Image (m) & DINO (m) & Label (m) & Train / val / test \\
\midrule
m-FLAIR-2~\cite{garioud2023flair,simumba2026geobench2} & land cover (13) & France & 0.2 & 3.2 & 0.2 & 4,049 / 1,022 / 3,022 \\
AI4Boundaries~\cite{dandrimont2023ai4boundaries} & fields (3) & Europe & $\approx1$ & $\approx16$ & $\approx1$ & 5,319 / 1,140 / 1,139 \\
PASTIS-HD~\cite{garnot2021panoptic,astruc2024omnisat} & crop type (19) & France & 1 & 16 & 1 & 1,455 / 482 / 496 \\
Open-Canopy-Small~\cite{fogel2025opencanopy,sharma2026vhrbench} & height & France & 1.5 & 24 & 1.5 & 6,634 / 737 / 13,675 \\
Chesapeake~\cite{claggett2025chesapeake} & land use/cover (18) & USA & 1 & 16 & 1 & 1,440 / 160 / 160 \\
S2NAIP-Urban~\cite{allenai2023s2naip} & urban multilabel (8) & USA & 1.25 & 20 & 1.25 & 6,198 / 499 / 734 \\
SpaceNet~7~\cite{vanetten2021spacenet} & buildings (2) & global & 2 & 32 & 2 & 788 / 266 / 303 \\
\midrule
xBD~\cite{gupta2019xbd,dietrich2025xbds12} & damage (3) & global & $\approx0.5$ & $\approx8$ & $\approx0.5$ & 5,860 / 1,033 / 1,172 \\
\bottomrule
\end{fullwidthtabular}

\endgroup
\end{table*}

\newsavebox{\featureUpsamplingTable}
\begin{lrbox}{\featureUpsamplingTable}
    \begin{minipage}{\columnwidth}
\centering
\captionof{table}{\textbf{Feature upsampling on Chesapeake.} Bilinear interpolation and frozen AnyUp~\cite{wimmer2026anyup} are compared for each source and their concatenation. All results use seed 42.}
\label{tab:anyup}
\begingroup\small
\setlength{\tabcolsep}{5pt}
\begin{tabular}{@{}lrr@{}}
\toprule
Method & mIoU (\%)$\uparrow$ & Boundary mIoU (\%)$\uparrow$ \\
\midrule
AE only (bilinear) & 29.99 & 15.25 \\
AE only (AnyUp) & 30.68 & 15.93 \\
\midrule
D only (bilinear) & 34.01 & 18.07 \\
D only (AnyUp) & 32.83 & 17.34 \\
\midrule
Concat (bilinear) & $35.38$ & $19.12$ \\
Concat (AnyUp) & $33.37$ & $17.74$ \\
\bottomrule
\end{tabular}
\endgroup
\end{minipage}

\end{lrbox}

\section{Datasets}
\label{sec:supp_datasets}

\Cref{tab:datasets} summarizes the seven main evaluation datasets and the additional building-damage dataset.
The main datasets cover canopy-height regression and semantic segmentation of crop types, field boundaries, land use and land cover, urban structures, and buildings, with label grids from 0.2 to 2\,m.
We use four datasets as released and curate the remaining four from public sources.
We will release the curated datasets and all split assignments.

\paragraph{Datasets used as released.}
\emph{m-FLAIR-2} is the FLAIR-2 subset of GEO-Bench-2~\cite{simumba2026geobench2}, drawn from the 0.2\,m aerial imagery of FLAIR~\cite{garioud2023flair} over France with the official domain-based splits.
We use each full $512\times512$ image patch at its native 0.2\,m resolution, with 12 main land-cover classes and an ``other'' class.
\emph{AI4Boundaries}~\cite{dandrimont2023ai4boundaries} provides background, field, and boundary labels derived from 2019 parcel declarations in seven European regions; we use its 1\,m orthophoto subset with the official random split and the central $480\times480$ pixels of each tile.
\emph{PASTIS-HD}~\cite{astruc2024omnisat} extends PASTIS~\cite{garnot2021panoptic}, 2,433 patches of $1.28\times1.28$\,km over France with crop-type annotations from the French Land Parcel Identification System, with SPOT~6--7 imagery resampled to 1\,m.
We use the official folds (1--3 / 4 / 5 for training / validation / test) and split each patch into four crops.
As the released labels lie on the 10\,m Sentinel-2 grid, we rasterize the parcel vectors at 1\,m and assign the PASTIS classes through the parcel identifiers.
\emph{Open-Canopy-Small} is the Open-Canopy-Small-Comparable release~\cite{sharma2026vhrbench} of Open-Canopy~\cite{fogel2025opencanopy}, which pairs 1.5\,m SPOT~6--7 imagery with lidar-derived canopy-height maps over France.
Each 1\,km tile contributes one centered $640\times640$ crop.
We adopt the evaluation masks from the original Open-Canopy study~\cite{fogel2025opencanopy}.

\paragraph{Curated datasets.}
\emph{Chesapeake} is built from the Chesapeake Bay land-use/land-cover database~\cite{claggett2025chesapeake}, which provides region-wide 1\,m labels; we use its 18-class schema and pair the labels with NAIP imagery of the matching year.
Splits are county-disjoint, and the imagery comes from the 2021 and 2022 acquisitions.
\emph{S2NAIP-Urban} selects S2NAIP~\cite{allenai2023s2naip} tiles within 5\,km of US cities with at least 50,000 inhabitants, following the urban rule of MAESTRO~\cite{labatie2026maestro}, and restricts their OpenStreetMap labels to 8 urban categories.
The NAIP imagery dates from 2019 to 2021, and the splits are geographically disjoint.
\emph{SpaceNet~7}~\cite{vanetten2021spacenet} provides monthly Planet mosaics with building footprints from 2017 to 2020.
We use the labeled locations to form location-disjoint training, validation, and test sets.
Building footprints are rasterized at 2\,m, and the imagery is resampled from about 4\,m to the same grid.
\emph{xBD}~\cite{gupta2019xbd} provides pre- and post-event VHR imagery with building-damage annotations; we adopt the corrected georeferencing and aligned Sentinel-1/2 acquisitions of xBD-S12~\cite{dietrich2025xbds12}.
We exclude two pre-2017 events for which AlphaEarth embeddings are unavailable (Pinery bushfire (2015) and Hurricane Matthew (2016)). Following~\cite{dietrich2025xbds12}, we use three classes (background, intact, and damaged) on the native VHR grids (approximately 0.44--0.50\,m).
The event-based split holds out Guatemala volcano, Sunda tsunami, Nepal flooding, and Santa Rosa wildfire for testing, and the remaining ten events are used for training and validation (\cref{sec:supp_damage}).

\paragraph{Embedding year.}
We match annual embeddings to recorded image acquisition years.
For Open-Canopy-Small, the year is read from the lidar acquisition metadata.
AI4Boundaries uses the parcel-label year (2019), as image acquisition dates are incomplete in the metadata.
For building-damage assessment, we follow the year-selection rule in \cref{sec:supp_damage}.

\begin{table*}[!b]
\centering
\caption{\textbf{Fusion without RGB.} We compare individual sources with their concatenation to assess fusion gains without additional RGB input. Even without RGB, concatenation outperforms either source alone on all tasks, demonstrating the complementarity of AlphaEarth and DINOv3 features.}
\label{tab:unguided_controls}
\begingroup\small
\setlength{\tabcolsep}{2pt}
\begin{fullwidthtabular}{\textwidth}{lrrrrrrr}
\toprule
Method & OC-S & PASTIS-HD & AI4B & Ches. & S2NAIP-U & SpaceNet7 & m-FLAIR-2 \\
 & MAE (m)$\downarrow$ & mIoU$\uparrow$ & mIoU$\uparrow$ & mIoU$\uparrow$ & mIoU$\uparrow$ & IoU$\uparrow$ & mIoU$\uparrow$ \\
\midrule
AE only~\cite{brown2025alphaearth} & $4.29{\scriptscriptstyle\,\pm0.01}$ & $42.20{\scriptscriptstyle\,\pm0.11}$ & $51.13{\scriptscriptstyle\,\pm0.06}$ & $29.50{\scriptscriptstyle\,\pm0.43}$ & $6.77{\scriptscriptstyle\,\pm1.25}$ & $25.01{\scriptscriptstyle\,\pm1.59}$ & $32.71{\scriptscriptstyle\,\pm0.08}$ \\
D only~\cite{simeoni2025dinov3,dinov3_vitl16_sat493m_hf} & $4.19{\scriptscriptstyle\,\pm0.00}$ & $30.87{\scriptscriptstyle\,\pm0.11}$ & $57.31{\scriptscriptstyle\,\pm0.15}$ & $34.40{\scriptscriptstyle\,\pm0.34}$ & $20.87{\scriptscriptstyle\,\pm0.32}$ & $29.36{\scriptscriptstyle\,\pm0.13}$ & $53.38{\scriptscriptstyle\,\pm0.39}$ \\
\midrule
Concat without RGB & $3.97{\scriptscriptstyle\,\pm0.01}$ & $49.26{\scriptscriptstyle\,\pm0.19}$ & $57.76{\scriptscriptstyle\,\pm0.19}$ & $35.13{\scriptscriptstyle\,\pm0.22}$ & $24.81{\scriptscriptstyle\,\pm0.14}$ & $29.84{\scriptscriptstyle\,\pm0.51}$ & $54.90{\scriptscriptstyle\,\pm0.28}$ \\
Concat with RGB & $3.43{\scriptscriptstyle\,\pm0.02}$ & $48.76{\scriptscriptstyle\,\pm0.22}$ & $60.93{\scriptscriptstyle\,\pm0.14}$ & $35.92{\scriptscriptstyle\,\pm0.22}$ & $22.53{\scriptscriptstyle\,\pm0.07}$ & $36.73{\scriptscriptstyle\,\pm0.88}$ & $53.44{\scriptscriptstyle\,\pm0.47}$ \\
\bottomrule
\end{fullwidthtabular}
\endgroup
\end{table*}

\section{Comparison with Feature Upsampling}
\label{sec:supp_anyup}
\suppressfloats[t]
\noindent\usebox{\featureUpsamplingTable}\par\vspace{\textfloatsep}

Image guidance helps recover spatial detail from coarse representations, as demonstrated by the guided single-source comparisons in \cref{sec:exp_ablations}.
We explore whether pretrained image-guided feature upsamplers can serve this purpose by upsampling each source independently to the label grid before fusion.
Here we expand the comparison in the main paper, examining the applicability, computational cost, and accuracy of this approach.

\paragraph{Choice of upsampler.}
Adapting image-guided feature upsamplers to our sources is not always straightforward.
Methods such as FeatUp~\cite{fu2024featup}, JAFAR~\cite{couairon2025jafar}, and LoftUp~\cite{huang2025loftup} are trained for specific encoders, requiring forward passes through those encoders during training.
This prevents direct adaptation to AlphaEarth, whose embeddings are released without a public encoder.
AnyUp~\cite{wimmer2026anyup} instead supports features from arbitrary encoders with a single set of released weights, so we apply the same frozen model to both AlphaEarth and DINOv3 in this comparison.

\paragraph{Setup.}
\Cref{tab:anyup} compares bilinear interpolation and AnyUp on Chesapeake, where \ourmodel{} shows a clear gain over the fusion baselines (\cref{tab:main_results}).
We evaluate AlphaEarth alone, DINOv3 alone, and their concatenation, using the same linear heads.
Both upsamplers map the 10\,m AlphaEarth and 16\,m DINOv3 grids to the 1\,m label grid; concatenation combines the two sources after upsampling.

\paragraph{Results.}
Upsampling both sources to the $640\times640$ label grid incurs substantial cost.
On the same GPU, AnyUp-based fusion requires 206\,s per training epoch and 19.3\,GiB peak memory, compared with 24\,s and 6.2\,GiB for \ourmodel{}.
The accuracy gains are also source-dependent (\cref{tab:anyup}): AnyUp improves AlphaEarth slightly but reduces DINOv3 from 34.01\% to 32.83\% mIoU.
For concatenation, AnyUp lowers mIoU from 35.38\% to 33.37\% compared with bilinear upsampling, while \ourmodel{} achieves a three-seed mean of 38.64\% mIoU (\cref{tab:main_results}).
These results show that pretrained per-source upsampling is both less effective and more computationally demanding than the learned joint readout of \ourmodel{} in this setting.

\section{Implementation Details}
\label{sec:supp_impl}

\paragraph{Architecture.}
The image encoder uses two convolutions and two ConvNeXt-style residual blocks~\cite{liu2022convnet} to produce 64-channel features at half the input resolution, which guide the queries and keys.
The source projections shared by the query, key, and value branches map DINOv3 features from 1,024 to 128 channels through two linear layers with an intermediate width of 64 and no intervening activation; AlphaEarth uses a single linear layer.
Attention values are refined on each source grid by a depthwise convolution followed by a feed-forward network with 64 hidden units.

\paragraph{Baseline adaptations.}
\label{sec:supp_baselines}
\label{sec:supp_unguided}
Following the baseline setup in \cref{sec:exp_setup}, gated fusion, GeminiFusion~\cite{jia2024geminifusion}, and CMX~\cite{zhang2023cmx} project each frozen source to 128 channels before fusion.
To test the complementarity of the frozen sources, \cref{tab:unguided_controls} compares their individual linear probes with concatenation, with and without RGB features.
Without RGB, concatenation outperforms either source alone on all seven benchmarks, showing that fusion gains arise from the complementarity of the two sources and do not depend solely on additional image features.

\paragraph{Training and validation.}
\label{sec:supp_training}
We use two warm-up epochs, gradient clipping at 5, and weight decay only on weight matrices. Early stopping is enabled from epoch 30 with a patience of ten validations. PASTIS-HD uses an effective batch size of four crops, and other datasets use a batch size of eight crops. For PinMix, queries are sampled with replacement and crop losses are weighted by valid-pixel counts; validation uses 16,384 fixed label coordinates per crop.

\section{Building-Damage Assessment}
\label{sec:supp_damage}

\paragraph{Data and splits.}
The original xBD dataset~\cite{gupta2019xbd} supplies pre/post VHR imagery and building-damage annotations; xBD-S12~\cite{dietrich2025xbds12} adds aligned Sentinel-1/2 acquisitions and corrected georeferencing.
Among the 16 disaster events, we exclude Pinery bushfire (2015) and Hurricane Matthew (2016), which predate the available AlphaEarth embeddings.
All methods use identical event-based splits and the same validation sampling procedure, with the three-class label definition and invalid-pixel exclusions of~\cite{dietrich2025xbds12}.
Sentinel pairs use the released $128\times128$ inputs; VHR pairs use $1024\times1024$ images.

\paragraph{Embedding year.}
For disasters after 2017, we use the annual AlphaEarth embedding from the preceding year. For 2017 disasters, we use the embedding of 2017, the first available annual product.

\paragraph{Training.}
For the Siamese U-Net baselines, we follow the training hyperparameters and augmentations of~\cite{dietrich2025xbds12}, including random flips, $90^\circ$ rotations, and the exclusion of a buffer around buildings from the training loss.
Gated fusion and \ourmodel{} use the shared fusion training recipe in \cref{sec:supp_training}, without these augmentations or the training buffer.

\paragraph{Metrics.}
Following~\cite{dietrich2025xbds12}, localization F1 measures building versus background prediction, and damage F1 is the harmonic mean of intact- and damaged-class F1 scores evaluated within ground-truth building footprints.
The composite score is $F1_{\rm comp}=0.3F1_{\rm loc}+0.7F1_{\rm dmg}$.

\section{Sensitivity Analyses}
\label{sec:supp_sensitivity}
\newsavebox{\windowSensitivityTable}
\begin{lrbox}{\windowSensitivityTable}
    \begin{minipage}{\columnwidth}
\centering
\captionof{table}{\textbf{Window sensitivity}. We compare local attention windows of different geographic extents.}
\label{tab:window_sensitivity}
\begingroup\footnotesize
\setlength{\tabcolsep}{2pt}
\begin{fullwidthtabular}{\columnwidth}{lrrr}
\toprule
Window & OC-S & Ches. & PASTIS-HD \\
 & MAE (m)$\downarrow$ & mIoU$\uparrow$ & mIoU$\uparrow$ \\
\midrule
30\,m & $\mathbf{2.872}{\scriptscriptstyle\,\pm0.011}$ & $38.03{\scriptscriptstyle\,\pm0.68}$ & $56.38{\scriptscriptstyle\,\pm0.49}$ \\
70\,m (default) & $2.910{\scriptscriptstyle\,\pm0.025}$ & $\mathbf{38.64}{\scriptscriptstyle\,\pm0.10}$ & $\mathbf{57.20}{\scriptscriptstyle\,\pm0.09}$ \\
110\,m & $2.894{\scriptscriptstyle\,\pm0.037}$ & $37.78{\scriptscriptstyle\,\pm0.34}$ & $56.77{\scriptscriptstyle\,\pm0.41}$ \\
\bottomrule
\end{fullwidthtabular}
\endgroup
\end{minipage}

\end{lrbox}
\begin{table*}[!b]
\centering
\caption{\textbf{Sensitivity to misregistration of the Earth embedding.} At test time, the AlphaEarth grid is shifted relative to the image, DINOv3 features, and labels along each of the four axis directions, and the results are averaged; models are not retrained. Parentheses show relative changes from each method's 0\,m result, computed from the displayed means.}
\label{tab:zshift}
\begingroup\small
\setlength{\tabcolsep}{2pt}
\begin{fullwidthtabular}{0.8\textwidth}{lrrrrr}
\toprule
Method & 0\,m & 2.5\,m & 5\,m & 10\,m & 20\,m \\
\midrule
\multicolumn{6}{l}{\textit{Open-Canopy-Small: MAE (m)$\downarrow$}} \\
Concat & 3.43 & 3.43 {\scriptsize $(0.0\%)$} & 3.44 {\scriptsize $(+0.3\%)$} & 3.45 {\scriptsize $(+0.6\%)$} & 3.50 {\scriptsize $(+2.0\%)$} \\
CMX~\cite{zhang2023cmx} & 3.05 & 3.06 {\scriptsize $(+0.3\%)$} & 3.09 {\scriptsize $(+1.3\%)$} & 3.18 {\scriptsize $(+4.3\%)$} & 3.45 {\scriptsize $(+13.1\%)$} \\
\ourmodel{} & \textbf{2.91} & \textbf{2.91} {\scriptsize $(0.0\%)$} & \textbf{2.93} {\scriptsize $(+0.7\%)$} & \textbf{3.00} {\scriptsize $(+3.1\%)$} & \textbf{3.24} {\scriptsize $(+11.3\%)$} \\
\midrule
\multicolumn{6}{l}{\textit{Chesapeake: mIoU (\%)$\uparrow$}} \\
Concat & 35.92 & 35.91 {\scriptsize $(0.0\%)$} & 35.89 {\scriptsize $(-0.1\%)$} & 35.77 {\scriptsize $(-0.4\%)$} & 35.40 {\scriptsize $(-1.4\%)$} \\
CMX~\cite{zhang2023cmx} & 36.14 & 36.13 {\scriptsize $(0.0\%)$} & 36.09 {\scriptsize $(-0.1\%)$} & 35.94 {\scriptsize $(-0.6\%)$} & 35.45 {\scriptsize $(-1.9\%)$} \\
\ourmodel{} & \textbf{38.64} & \textbf{38.63} {\scriptsize $(0.0\%)$} & \textbf{38.60} {\scriptsize $(-0.1\%)$} & \textbf{38.47} {\scriptsize $(-0.4\%)$} & \textbf{38.06} {\scriptsize $(-1.5\%)$} \\
\midrule
\multicolumn{6}{l}{\textit{PASTIS-HD: mIoU (\%)$\uparrow$}} \\
Concat & 48.76 & 48.72 {\scriptsize $(-0.1\%)$} & 48.59 {\scriptsize $(-0.3\%)$} & 48.10 {\scriptsize $(-1.4\%)$} & 46.40 {\scriptsize $(-4.8\%)$} \\
CMX~\cite{zhang2023cmx} & 55.82 & 55.78 {\scriptsize $(-0.1\%)$} & 55.68 {\scriptsize $(-0.3\%)$} & 55.25 {\scriptsize $(-1.0\%)$} & 53.53 {\scriptsize $(-4.1\%)$} \\
\ourmodel{} & \textbf{57.20} & \textbf{57.18} {\scriptsize $(0.0\%)$} & \textbf{57.11} {\scriptsize $(-0.2\%)$} & \textbf{56.82} {\scriptsize $(-0.7\%)$} & \textbf{55.54} {\scriptsize $(-2.9\%)$} \\
\bottomrule
\end{fullwidthtabular}
\endgroup
\end{table*}

\subsection{Attention Window Size}
\label{sec:supp_window}

We evaluate the sensitivity of \ourmodel{} to the extent of the local attention window (\cref{tab:window_sensitivity}). The default 70\,m window performs best on Chesapeake and PASTIS-HD, while a smaller 30\,m window slightly improves Open-Canopy-Small MAE (2.872 versus 2.910\,m). A larger 110\,m window offers no consistent advantage while increasing the number of attended tokens and the associated computational cost. We therefore adopt 70\,m as a practical balance between sufficient spatial context and computational efficiency.

\noindent\usebox{\windowSensitivityTable}\par\vspace{\textfloatsep}

\subsection{Misregistration of the Earth Embedding}
\label{sec:supp_zshift}

To measure how sensitive the fusion is to registration errors, we shift the AlphaEarth grid by 2.5, 5, 10, and 20\,m relative to the image, DINOv3 features, and labels at inference, averaging over four axis directions without retraining. We compare \ourmodel{} with Concat and CMX, and the results are shown in \cref{tab:zshift}.

On all three datasets, small offsets have limited impact: shifts up to 5\,m change all reported scores by at most 1.3\%. On PASTIS-HD and Chesapeake, \ourmodel{} maintains small relative mIoU drops even at 20\,m (2.9\% and 1.5\%, respectively). Canopy-height estimation on Open-Canopy-Small is more sensitive to misregistration: \ourmodel{}'s MAE rises from 2.91 to 3.24\,m at 20\,m, but it still achieves the lowest MAE at every tested offset.

\end{document}